\documentclass{article}
\usepackage{microtype,graphicx,booktabs,amsmath,amssymb,amsthm,mathtools,xcolor}
\usepackage[hyperfootnotes=false]{hyperref}
\usepackage[preprint]{icml2027}
\definecolor{ctrlc}{HTML}{304E91}
\hypersetup{colorlinks=true,citecolor=ctrlc,urlcolor=ctrlc,linkcolor=ctrlc,
 pdftitle={ReflexNN: A Neural Architecture for Editable Memory and Procedural Control}}
\newtheorem{proposition}{Proposition}
\newcommand{\op}[1]{\texttt{#1}}
\newcommand{\normzero}[1]{\lVert#1\rVert_0}

\icmltitlerunning{ReflexNN: A Neural Architecture for Editable Memory and Procedural Control}
\begin{document}
\twocolumn[
\icmltitle{ReflexNN: A Neural Architecture for\texorpdfstring{\\}{}
Editable Memory and Procedural Control}
\begin{icmlauthorlist}
\icmlauthor{Hailong Jiang}{ysu}
\end{icmlauthorlist}
\icmlaffiliation{ysu}{Youngstown State University, Youngstown, Ohio, USA}
\icmlcorrespondingauthor{Hailong Jiang}{hjiang@ysu.edu}
\icmlkeywords{associative memory, neural program execution, continual learning, model editing}
\vskip 0.3in]
\printAffiliationsAndNotice{}
\begin{abstract}
A correction to one memory can change the next instruction and, through it, an entire computation. We propose ReflexNN, a neural architecture that makes this dependence explicit. A sparse recurrent network retrieves symbols and their successors. A threshold network learned from demonstrations decides when to query memory, commit a result, or call another procedure. We characterize when a teacher can correct an association by changing only weights leaving its active units while preserving every other registered response. We then give a sufficient condition for preserving a complete execution. Across eight synthetic worlds, refining three control regions per world retains all 480 old tasks and solves 469 of 480 new ones. Overwriting the same regions retains 192. A separate capacity study finds that the fraction of sources admitting protected writes falls from 100\% at eight symbols to 51.2\% at 32. Direct evaluation of the learned rules reproduces the operation sequences. Jaccard cue matching eliminates the remaining failures.
\end{abstract}

\section{Introduction}
Consider two lessons for a network that follows a route. The first corrects the destination reached by a single move. The second asks the network to visit a group of destinations in reverse order. One lesson changes what a move does. The other changes when to issue it.

A corrected memory may trigger a different procedure. A shift in many internal responses may leave every decoded answer unchanged. We ask \emph{when does protecting a set of neural responses also protect the behavior of a program that uses them?}

Associative networks retrieve patterns from partial inputs \citep{hopfield1982}. Neural interpreters learn to call programs and pass arguments \citep{reed2016,mirman2018}. Programmable neural machines already combine associative storage and gated execution \citep{katz2019,davis2022}. These precedents motivate a more specific design problem. Which connections can a lesson change, and which execution paths depend on them?

\begin{figure*}[t]
\centering
\includegraphics[width=\textwidth]{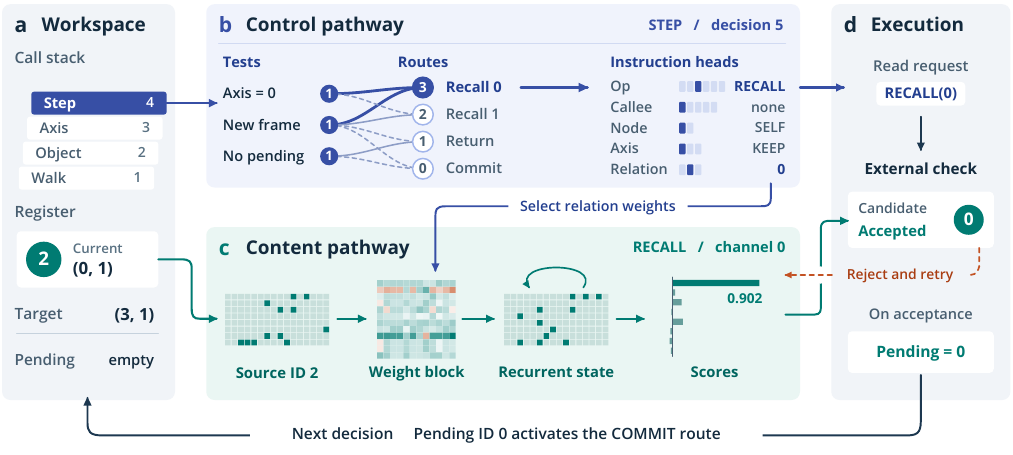}
\caption{\textbf{A memory read changes the next instruction.} At decision 5 in world 230101, the active frame (a) drives a learned threshold network (b). Solid and dashed edges require true and false tests. Route 3 selects relation 0. Panel (c) shows the actual 128-unit groups in row-major order, the $12\times12$ submatrix between active source and successor units (teal positive, orange negative), and eight identity scores. The full matrix is used for inference. The checker (d) accepts identity 0, enabling \op{COMMIT} at decision 6.}
\label{fig:net}
\end{figure*}

We propose \textbf{ReflexNN}. A \emph{content reflex} maps a cue or a symbol--relation pair to a candidate identity. A \emph{control reflex} maps a region of working states to an instruction. The two pathways communicate through a stack and registers (Figure~\ref{fig:net}). On acceptance, an identity selects its registered group of active units for the next relation read. This choice makes the inputs to a multi-step chain of reads enumerable, even when the first cue is incomplete.

We derive the smallest change on active rows that preserves other registered drives and measure how often such a change exists. We then give a sufficient condition for preserving whole executions. Finally, we edit both pathways and replace components at inference to separate the effects of representation, teaching, and verification.

\section{ReflexNN}
\label{sec:arch}
\subsection{From a condition to a response}
A task provides binary cues and a goal tree. Each leaf points to a cue slot and specifies two desired attributes. Internal nodes group children. The network must identify each object and transform it to reach its target. It receives no execution trace at test time. Success requires all goals to be met and the stack to be empty.

The workspace $s_t$ contains registers, observed attributes, and a stack. Its top frame holds a procedure $p$, a goal node, an attribute argument, a cursor, a return flag, the last operation, and a pending candidate. The control network emits instruction $a_t$. The content response $c_t$ is empty except on two read operations. A fixed transition $U$ couples the pathways.

\begin{equation}
 a_t=C_p(s_t),\qquad s_{t+1}=U(s_t,a_t,c_t).
 \label{eq:step}
\end{equation}
Weights stay fixed throughout a run.

\paragraph{A common unit of learning.}
Both pathways form a condition activity $q$ and read out a response through a matrix $B$. A memory read uses a distributed group as its condition. An instruction uses a single active control unit. For a teaching event with target $y$, we express both normalized association writes and addressed corrections as
\begin{equation}
  \hat y=qB,\qquad B^+=B+\eta v(y-\hat y), \quad qv=1.
  \label{eq:write}
\end{equation}
Here $q,\hat y,y$ are rows, $v$ is a column, and $\eta\in\{0,1\}$ gates the write. An open gate makes the same condition read out $y$ immediately. The choice of $v$ determines which other responses change. Activity formation and gate induction have their own learning rules.

\begin{figure*}[t]
\centering
\includegraphics[width=\textwidth]{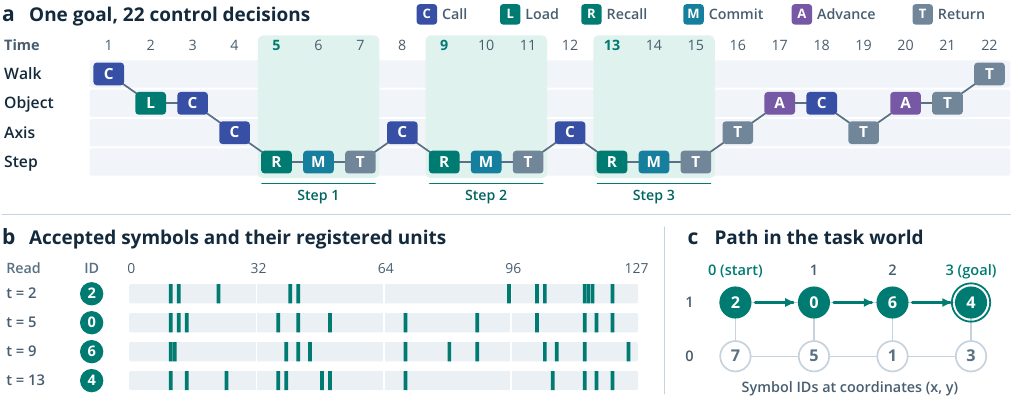}
\caption{\textbf{One circuit, three invocations.} (a) Each mark gives the active procedure and its instruction. Shading marks calls to the step procedure. (b) Each accepted identity selects a canonical group of 12 units for subsequent reads. (c) Three applications of relation 0 move the register from identity 2 to 4 via 0 and 6. All panels show the same run as Figure~\ref{fig:net}.}
\label{fig:circuit}
\end{figure*}

\subsection{Content reflexes}
\label{sec:content}
\paragraph{Registering a symbol.}
A teacher supplies a binary cue $x_i\in\{0,1\}^{96}$ and a symbol identity $i$. A fixed sparse projection $F$ induces a binary group of at most $K=12$ units in a population of 128. Let $T$ keep the largest $K$ entries above $0.1$, replacing them by ones and the rest by zeros, and let $m(x)=\max(1,\sqrt{\normzero{x}})$. The canonical group is $g_i=T(x_iF/m(x_i))$. Keeping $F$ fixed makes this group reproducible even as the learned cue projection $P$ changes. We seal the registered groups before teaching relations.

Each cue presentation strengthens cue-to-group connections and connections among coactive units,
\begin{align}
 \Delta P &=0.02\,x_i^\top g_i, \nonumber\\
 \Delta R &=\tfrac{0.25}{K-1}\operatorname{offdiag}(g_i^\top g_i).
 \label{eq:hebb}
\end{align}
The diagonal is removed to exclude self-excitation. The identity readout $O$ uses Eq.~\ref{eq:write} with $q=g_i$, $v=g_i^\top/\normzero{g_i}$, and the one-hot target $e_i^\top$. All groups in our probes are nonempty. For a new edge $(i,r,j)$, the same rule writes target $g_j$ to $B_r$. Subsequent relation lessons use protected directions (Section~\ref{sec:edit}). Positive and negative increments are accumulated separately and subtracted at read time.

\paragraph{Recalling an object or a successor.}
The instruction selects a drive.
\begin{equation}
 d=\begin{cases}
 x(F+P)/m(x) & \op{LOAD},\\
 g_i B_r & \op{RECALL}(r).
 \end{cases}
 \label{eq:drive}
\end{equation}
The first uses the observed cue, possibly incomplete. The second uses the registered group of the accepted symbol in the current slot. In particular, a noisy estimate of a group is never propagated directly through a long chain of relations. Optional private residuals are described in Appendix~\ref{app:impl}.

\paragraph{Recurrent competition.}
Both drives feed the same sparse recurrent population. We set $J=D^{-1/2}RD^{-1/2}$, where $D$ contains the row sums of $R$ and isolated units have zero inverse degree. Starting at $h=T(d)$, the network exchanges active and inactive units to increase
\begin{equation}
 \Phi(h;d)=h d^\top+\tfrac{\gamma}{2}hJh^\top,\qquad \gamma=0.5.
 \label{eq:energy}
\end{equation}
Let $u=d+\gamma hJ$. Replacing active $i$ with inactive $j$ changes this objective by $u_j-u_i-\gamma J_{ij}$ because $J$ is symmetric with zero diagonal. At each step we take the best improving swap with $u_j>0.1$. We stop after five swaps or when no admissible gain exceeds $10^{-10}$. Each accepted swap preserves cardinality and increases the objective. Neither property implies that the group encodes the correct answer.

The final activity yields symbol scores $hO$. A supplied checker tests the highest positive unmasked score against the hidden source identity for \op{LOAD} or the true successor for \op{RECALL}. Rejection masks that candidate for this read. The system can try up to three candidates. The checker returns one bit. An unsuccessful read halts the run. Once the system writes a symbol to a register, an observation function supplies its current attributes.

\begin{figure*}[t]
\centering
\includegraphics[width=\textwidth]{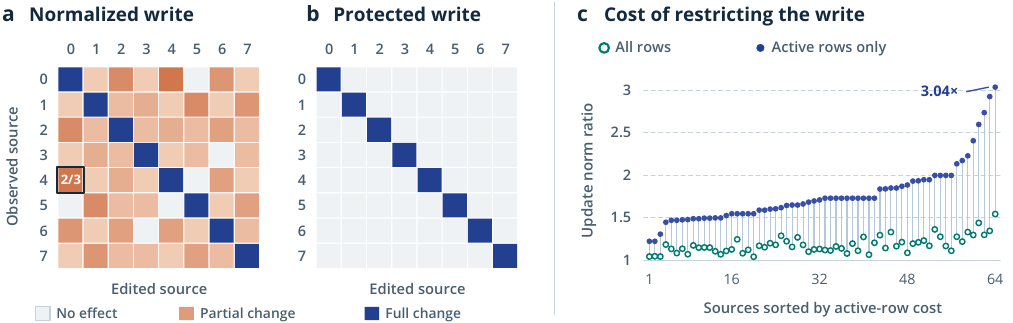}
\caption{\textbf{The spatial extent of a memory edit.} (a,b) Entry $(k,i)$ is the fraction of the correction to source $i$ that reaches source $k$ in world 230101. Groups 0 and 4 share eight of twelve units. The protected update cancels every off-diagonal effect. (c) For each of 64 base sources, the two marks show the minimum update norm relative to the ordinary write with the same error. Restricting the update to active rows raises its cost for every source.}
\label{fig:scope}
\end{figure*}

\subsection{Control reflexes}
\label{sec:control}
\paragraph{Learning conditions.}
A demonstration is a sequence of procedure identifiers, workspace vectors, and target instructions. The teacher declares procedure boundaries. For each procedure, we construct binary predicates from typed equalities and ordered comparisons on 17 fields. For example, a cursor and a child count can be compared, whereas a symbol identifier and an opcode cannot. The learner greedily selects the predicate with largest information gain on \emph{joint} instruction labels, splitting until labels agree. It rejects inseparable examples or a split exceeding the depth limit. Thus supervision determines both the gates used and their responses.

\paragraph{Executing the learned network.}
The selected tests form the binary vector $b_p(s)$. Each path to a leaf becomes a row $A_\ell$ with entries $+1$, $-1$, or $0$ for required true, required false, or unused tests. Let $n^-_\ell$ count negative entries. A hard-threshold unit fires when all literals match,
\begin{equation}
 z_\ell=\mathbf{1}\!\left\{A_\ell b_p(s)^\top+n^-_\ell
       \geq \normzero{A_\ell}-\tfrac12\right\}.
 \label{eq:gate}
\end{equation}
The instruction readout $zW_p$ concatenates five categorical heads for operation, callee, node binding, attribute binding, and relation. Execution halts unless one unit fires and every head has a supported value. The base model has 19 outputs per procedure, including null choices. The circuit exposes the outgoing weights of each route and computes exactly the partition of the fitted tree.

\paragraph{Closing the loop.}
A \op{CALL} selects a callee and binds a node and an attribute in a fresh frame. \op{RETURN} restores the parent and sets its return flag. \op{ADVANCE} increments the cursor. \op{LOAD} writes an accepted identity directly. \op{RECALL} places a successor in a pending slot, and \op{COMMIT} writes it to the register. Keeping recall separate from commitment lets the next control condition depend on the presence of a candidate. The runtime validates arguments, performs stack operations, and checks resource limits. It contains no fallback procedure for a missing decision.

\paragraph{An execution in full.}
Figure~\ref{fig:circuit} follows one object from $(0,1)$ to $(3,1)$. At decision 5 the step procedure tests for axis zero, an unset last operation, and an empty pending slot. The bits $(1,1,1)$ activate unit 3. Relation 0 from symbol 2 gives identity 0 a score of $0.902$, ahead of the next candidate at $0.104$. Acceptance changes the bits to $(1,0,0)$ for unit 0 (\op{COMMIT}), then to $(1,0,1)$ for unit 1 (\op{RETURN}). The updated coordinate triggers two more calls.

\section{Teaching and revising a computation}
\label{sec:edit}
A teacher may change the response to an existing condition or refine the condition to isolate a new context.

\subsection{Protecting other associations}
Stack the canonical groups into $G$ and consider changing the successor of source $i$ under relation $r$. Write $E=g_j-g_i B_r$ for the desired change in drive. An ordinary normalized write also changes the drive at source $k$ by
\begin{equation}
  \Delta d_k = \frac{g_k g_i^\top}{\normzero{g_i}}E.
  \label{eq:spill}
\end{equation}
We restrict the update to $S=\operatorname{supp}(g_i)$ and solve $G_{:,S}v_S=e_i$, padding with zeros elsewhere. This limits the rows written while requiring a global calculation to determine the direction.

\begin{proposition}[Cost of a protected write]
\label{prop:cost}
Let $a=g_{i,S}^\top$, $M=G_{-i,S}$, and $\Pi$ be orthogonal projection onto $\ker M$. For $E\ne0$, a write supported on $S$ can change the addressed drive by $E$ and preserve all others exactly if and only if $\Pi a\ne0$. The least Frobenius norm change is
\begin{equation}
  (\Delta B_r)_{S,:}=\frac{\Pi a}{\|\Pi a\|_2^2}E.
  \label{eq:protect}
\end{equation}
Its norm is $\|a\|_2/\|\Pi a\|_2$ times that of the ordinary normalized write.
\end{proposition}
\begin{proof}
Each column $w$ of the update must satisfy $Mw=0$ and $a^\top w=E_k$ for its output coordinate $k$. In the null space, $a^\top w=(\Pi a)^\top w$. If $\Pi a=0$, a nonzero coordinate is impossible. Otherwise Cauchy--Schwarz gives the unique minimum-norm solution $w=E_k\Pi a/\|\Pi a\|_2^2$. Summing squared column norms and comparing with $aE/\|a\|_2^2$ gives the ratio.
\end{proof}

Equivalently, adding $a^\top$ to $M$ must increase its rank by one. A full-rank global memory can fail this test. Take three groups $(1,1,0)$, $(1,0,1)$, and $(0,1,1)$. For the first source, $M=I_2$ on its active units. Both coefficients must vanish to protect the other two sources. Allowing the inactive third unit gives the solution $(1/2,1/2,-1/2)^\top$. The distinction between these two constraints drives the capacity experiment in Section~\ref{sec:scale}.

Conversely, $G_{:,S}$ need not have full row rank. The solve requires only the particular vector $e_i$ to be in its column space. In the base study, just eight of the 64 restricted matrices have full row rank, yet all 64 sources admit a protected write.

We cache feasible directions when sealing the groups. A small $\|\Pi a\|_2$ makes isolation costly even before it becomes impossible (Figure~\ref{fig:scope}). On an infeasible solve, a separate, conditionally allocated memory can store a residual for a unique full-size group (Appendix~\ref{app:impl}). This consumes additional parameters and falls outside Proposition~\ref{prop:cost}.

\subsection{Refining a control region}
To replace a command, we apply Eq.~\ref{eq:write} to $W_p$ with $q=z$ and $v=z^\top$. A change of one categorical value clears one coefficient and sets another. Every state on the same route now receives that new field value. 

For a context-dependent lesson, the learner keeps labeled states as anchors and fits a subtree only in each region with conflicting commands. It conjoins each new path with its parent path. Every anchor must retain its label. Identical states with incompatible labels cause the update to fail. A new procedure receives a fresh address and gates. Widening a callee head preserves its old semantic columns. The guarantee below covers runs that avoid the refined parent.

\begin{proposition}[Preservation of executions]
\label{prop:path}
Fix the task, checker, observation function, registered groups, and deterministic runtime, including all budgets. Apply feasible protected writes to a set of relation edges and replace or refine selected control regions as above. Keep the remaining content parameters and the meanings of old instructions fixed. In exact arithmetic, any original run that avoids those edges and regions has the same sequence of workspace states, checks, and termination outcome after the edits.
\end{proposition}
\begin{proof}
Start from the same workspace. Outside each edited region the old unit is inactive, and its path is a necessary condition of every replacement unit. The decoded command therefore agrees. A cue read is unchanged because relation matrices do not enter its drive. A relation read at any other registered source has identical drive by Eq.~\ref{eq:protect}, hence identical swaps, scores, and candidate checks. Equation~\ref{eq:step} produces the same next state. Induction covers all decisions, including failure and return.
\end{proof}

The guarantee is restricted to registered relation inputs. Floating-point execution also requires sufficient comparison margins.

\begin{figure*}[t]
\centering
\includegraphics[width=\textwidth]{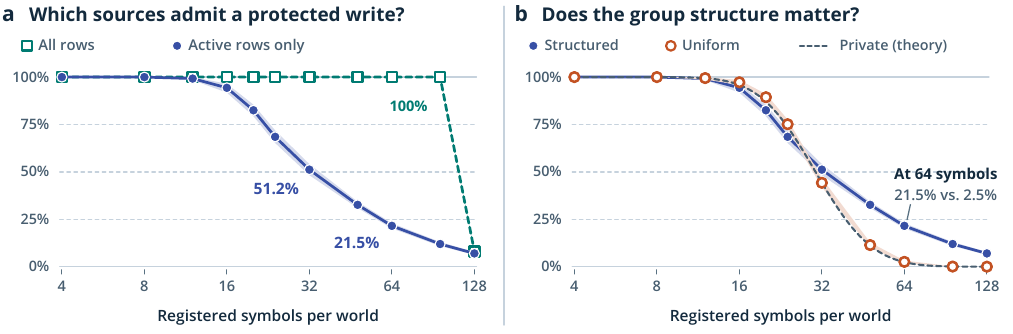}
\caption{\textbf{Preserving every other drive becomes harder as the memory fills.} (a) Each point counts individually feasible sources across 32 worlds. (b) Uniform groups independently sample 12 of 128 units. The dashed curve is the exact probability of a private unit under uniform sampling, a sufficient condition for feasibility. Shading shows pointwise 95\% bootstrap intervals over worlds. The horizontal scale is logarithmic. This experiment measures write feasibility alone.}
\label{fig:capacity}
\end{figure*}

\section{Experiments}
\label{sec:exp}
\subsection{Tasks and protocol}
Each world randomly assigns eight symbols to a $4\times2$ grid with wraparound. Two relation channels increment one coordinate each. Their assignment to axes varies across worlds. Each symbol has 12 active features. Four features are common to its family and eight are sampled from a family-specific pool. Test cues are complete or retain six of the twelve features. Goal trees specify target coordinates and groupings. The system must satisfy all leaves within 512 decisions, respect the required order where specified, and return with an empty stack.

We distinguish two teaching studies from retrospective analyses. In the \emph{base study}, eight worlds receive four presentations of each symbol and two of each labeled edge. In each world, 32 demonstrations give 488 decisions for four procedures that traverse a group, process an object, update an attribute, and take a step. Control demonstrations use objects 0 and 1 as starting points. Evaluation starts from objects 2 through 7 and includes rearranged pairs and nested groups of three or four objects. All eight identities are known to the content pathway. In the \emph{growth study}, eight fresh worlds receive an additional curriculum.

The curricula and main controls were fixed before testing. The exhaustive edits, channel exchange, tighter check budget, inference substitutions, and separate capacity study are retrospective. Tasks within a world share weights and cues. We report counts by world (Appendix~\ref{app:data}) and resample entire worlds for capacity.

\subsection{How far does a correction spread?}
\label{sec:extent}
We redirect each of 16 edges in each base world to every other target, resetting between edits. We compare Eqs.~\ref{eq:spill} and~\ref{eq:protect} on all sources of that channel before checking.

\begin{table}[t]
\centering
\caption{\textbf{Single-edge corrections.} Each method receives 896 edits. A drive changes if its maximum absolute coordinate difference exceeds $10^{-10}$. The seven other sources per edit give 6,272 comparisons.}
\label{tab:edits}
\small
\begin{tabular*}{\columnwidth}{@{\extracolsep{\fill}}lrr@{}}
\toprule
Measurement & Normalized & Protected \\
\midrule
Correct new first choices & 896 & 896 \\
Other drives changed & 5,068 & 0 \\
Other first choices changed & 13 & 0 \\
Largest other drive change & 0.667 & $2.0\times10^{-15}$ \\
\bottomrule
\end{tabular*}
\end{table}

Both methods recover every requested target. Their effects elsewhere differ (Table~\ref{tab:edits}). In world 230101, editing the successor of source 0 transmits two thirds of the change to source 4 (Figure~\ref{fig:scope}a). Redirecting its channel-0 edge from 6 to 5 moves six other drives without changing any of their first choices. Across all worlds the ordinary rule alters 5,068 drives but only 13 first choices. Thus measuring decoded accuracy alone hides most interference. 

All 64 sources admit an exact protected direction. The median norm factor relative to the ordinary write is 1.72 (range 1.22--3.04). Allowing updates on inactive rows, as in a full pseudoinverse solve, reduces the required norm for every source. The median ratio between the two protected alternatives is 1.44. Restricting where the network writes therefore has a separate cost from requiring it to preserve the other responses.

\subsection{How many sources remain editable?}
\label{sec:scale}
We increase the number of symbols from 4 to 128, holding the projection size, activity cap, and cue generator fixed. Each of 32 independent worlds supplies a nested sequence of groups. At each size we ask, separately for every source, whether a nonzero correction can preserve all other drives using only its active rows. We compare with the same constraints using all 128 rows. No controller or task accuracy enters this experiment.

At eight symbols all 256 sources are feasible. At 32 symbols only 524 of 1,024 are feasible (51.2\%, world-bootstrap 95\% interval 48.2--54.1\%). At 96 symbols all 32 group matrices still have full row rank, yet just 367 of 3,072 sources admit a restricted write (Figure~\ref{fig:capacity}a). From 20 symbols onward, every world has at least one infeasible source.

\paragraph{A private unit often explains feasibility.}
A unit that fires for only one registered group provides a direction immediately. Put weight one on that unit and zero elsewhere. Shared units can also cancel one another's effects. At 16 symbols, 45 of 483 feasible sources have no private unit. At 64, only three of 441 lack one. With each group drawn independently as a uniform 12-subset, just 52 of 2,048 sources remain feasible at 64 symbols, versus 441 for the projected groups (Figure~\ref{fig:capacity}b). The ordering reverses at 16 symbols. Appendix~\ref{app:capacity} derives the uniform private-unit probability and gives all eleven sizes. These generators differ in several respects, so the comparison cannot attribute the difference to a particular feature of the projection.

\begin{figure*}[t]
\centering
\includegraphics[width=\textwidth]{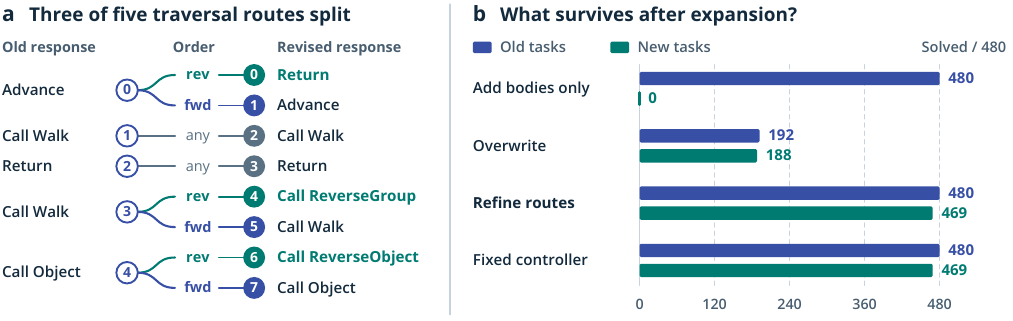}
\caption{\textbf{Learning when to call a new procedure.} (a) Three learned routes of the traversal procedure split on an observed order bit in world 240101. Numbers index units before and after expansion. Labels show the operation and, for calls, the callee. (b) Each bar counts completions across eight growth worlds. Retaining the forward branches protects old behavior while exposing the new procedures to their callers.}
\label{fig:growth}
\end{figure*}

\subsection{Can the controller use what it learns?}
\label{sec:base}
In all eight base worlds, the learner selects ten tests and fifteen conjunction units in total. It solves all 480 tasks, tying a hand-written controller that uses the same learned content and checker. One four-object run takes 94 decisions and eight frames. Limiting stack depth to the demonstration maximum of five loses all 192 three- and four-object tasks. Removing instruction teaching or call bindings leaves no executable policy and solves zero tasks.

The typed predicate pool is an important source of prior knowledge. Allowing comparisons across unrelated field types yields 322 successes, 100 repeated loads, and 58 premature returns. Matching the additional opcode constants in the untyped variant leaves the total unchanged. Disabling recurrent swaps retains all 480 base successes. Reducing the checker to one candidate per read yields 464.

\paragraph{A local instruction can have broad effects.}
Substituting \op{RETURN} for \op{COMMIT} in the step procedure leaves 96 successes. Passing the cursor in place of the selected attribute in a separate intervention leaves 192. In each case, one teacher-specified change per world restores 480 successes by clearing one coefficient and setting another. This large reach is consistent with Proposition~\ref{prop:path}. Many tasks visit the same affected route.

\subsection{Can new procedures coexist with old ones?}
\label{sec:growth}
A visible order field now indicates whether to traverse children or attributes in reverse. The teacher provides two new procedure addresses for reverse object processing and reverse group traversal. A further 24 demonstrations supply 592 decisions per world. The learner fits the new bodies and refines three of the five regions of the original traversal procedure (Figure~\ref{fig:growth}a). Old and new calls can occur in a single nested task.

Adding procedure bodies alone solves none of the 480 new tasks. Replacing the responses of entire parent regions solves 188 new tasks while losing 288 old successes. Splitting each conflicting region on the order field retains all 480 old tasks and solves 469 new ones (Figure~\ref{fig:growth}b). A hand-written controller matches the outcomes task by task. Maximum depth rises from six frames in the new demonstrations to twelve in evaluation. After eight further fault--correction pairs, the full-panel totals return to 480 and 469.

\subsection{When must both pathways change?}
\label{sec:swap}
We exchange the meanings of channels 0 and 1 in the checker while keeping cues, grid, and goals fixed. In each base world we fork four copies. A content update teaches all 16 relabeled edges. A control update reverses the relation field on the two \op{RECALL} routes. We test the four combinations of these updates.

Without edits, only the 96 tasks requiring no movement succeed. Updating content alone also solves 96. Each remaining task applies valid moves along the wrong axis and repeats a workspace. Updating control alone solves 98. Memory still favors the old successor, but the checker recovers two movement tasks. Coordinated edits restore all 480 original final states, decision counts, and check counts. A fixed adapter could also rename the channels. The intervention isolates the distinct roles of the two pathways under a changed interface.

\subsection{What depends on the neural implementation?}
\label{sec:recur}
\begin{figure*}[t]
\centering
\includegraphics[width=\textwidth]{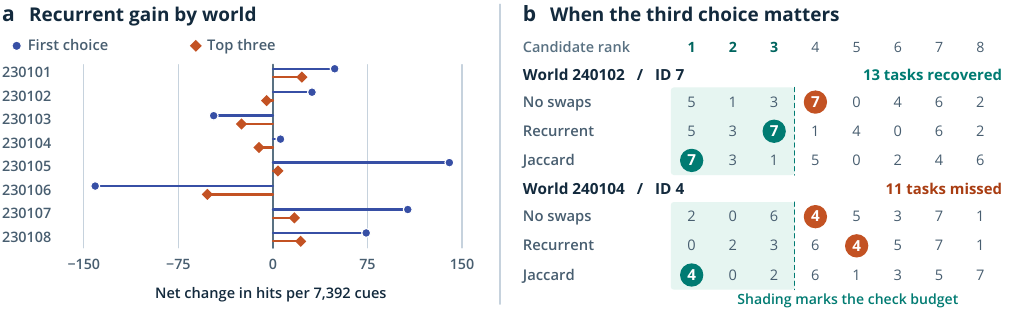}
\caption{\textbf{Recurrence can move the correct identity across the check budget.} (a) Each point shows the change in hits after allowing recurrent swaps, relative to the initial activity, on all half cues in one base world. (b) Two partial cues explain the task differences in the growth study. Rows rank all eight identities by score. Circles mark the correct identity. Only positive scores within the shaded ranks are eligible for checking.}
\label{fig:rec}
\end{figure*}

\paragraph{Read quality depends on the check budget.}
We enumerate all $\binom{12}{6}=924$ half cues for each base symbol, giving 59,136 labeled observations. We count a hit if the true symbol has positive score and rank at most $k$. Compared with stopping at $T(d)$, recurrence repairs 1,823 first choices and breaks 1,604. At $k=3$ it gains 186 hits and loses 213 (Figure~\ref{fig:rec}a). Maximizing Eq.~\ref{eq:energy} offers no guarantee of improved coverage.

In the growth panel, disabling swaps lowers new-task success from 469 to 456. All thirteen gains arise from a single cue that moves from fourth to third place. For the cue behind all eleven remaining failures, the correct symbol falls from fourth to fifth. Both ranks exceed the budget (Figure~\ref{fig:rec}b). This explains how a small change in one ranking can dominate the aggregate result.

\begin{table}[t]
\centering
\caption{\textbf{Inference substitutions after teaching.} Each task column is out of 480. The last column counts individual rejected candidates across all 1,440 tasks. The last row combines logical routes, Jaccard retrieval, and a table of taught edges.}
\label{tab:sub}
\small
\begin{tabular*}{\columnwidth}{@{\extracolsep{\fill}}lrrrr@{}}
\toprule
Implementation & Base & Old & New & Rejects \\
\midrule
ReflexNN & 480 & 480 & 469 & 128 \\
Logical routes & 480 & 480 & 469 & 128 \\
Jaccard cue read & 480 & 480 & 480 & 11 \\
All substitutions & 480 & 480 & 480 & 11 \\
\bottomrule
\end{tabular*}
\end{table}

\paragraph{Equivalent control and a stronger cue baseline.}
We replay the trained models with the learned conjunctions evaluated as literal tests. Across 1,440 runs, procedure and operation sequences, accepted identities, check counts, final workspaces, and termination outcomes agree exactly with threshold execution. We next replace only cue scoring by Jaccard similarity to the taught complete cues. This solves all 1,440 tasks. The gain comes entirely from one cue. Adding logical control and a relation table reconstructed from the teaching log gives the same totals (Table~\ref{tab:sub}).

These comparisons reuse learned conditions, teaching data, and the checker. Pure feature deletion favors Jaccard, which reaches the deterministic cue-only ceiling on the exhaustive census (Appendix~\ref{app:repro}). The present tasks provide no accuracy advantage for the neural realization.

\section{Related work}
\paragraph{Learning to execute instructions.}
We draw the distinction between content and control reflexes from an early proposal by \citet{liang2018,liang2019}. The Neural Virtual Machine and NeuroLISP execute programs with associative circuits \citep{katz2019,davis2022}. Neural Programmer-Interpreters learn calls and arguments, including the addition of program embeddings with earlier components held fixed \citep{reed2016}. Trace supervision can train neural machines \citep{mirman2018}, and neural production systems learn sparse rule selection \citep{didolkar2021}. Here we revise an \emph{existing caller} while retaining its old responses. Compiling a learned partition into threshold units uses the established relationship between trees and networks \citep{biau2018}.

\paragraph{Associative writes and network editing.}
We build on recurrent retrieval and sparse assemblies \citep{hopfield1982,papadimitriou2020}. ReflexNN uses supervised error writes alongside coactivation updates. Related work learns plasticity rules or writes prediction errors into fast weights \citep{miconi2018,schlag2021}. Pseudoinverse associative memories already support exact interpolation on independent keys \citep{kohonen1981}. Minimum-change secant updates provide the underlying least-norm principle \citep{dennis1979}.

Rank-one editing targets associations \citep{meng2022}, and null-space projection protects stored keys \citep{fang2025}. Network repair can specify regions where a function must stay unchanged \citep{fu2022}. Our use of these ideas imposes two simultaneous constraints. Only weights leaving active units may change, and every other registered drive must remain fixed. The architectural step is to make each accepted identity re-enter through one of these registered groups. This lets the linear constraint apply repeatedly during execution.

\section{Discussion and limitations}
Two uses of sparsity play different roles. Overlapping content units allow several memories to share weights, at the cost quantified in Figure~\ref{fig:scope}. In the controller, mutually exclusive units make a response easy to replace, but each unit covers many states. Here the difficulty is finding a predicate that separates old and new obligations.

The path guarantee is silent about executions that enter a revised region. Their retention depends on the observed conditions and stored anchors. A single bit from a truthful checker already conveys strong supervision. Procedure boundaries, types, binding semantics, and stack operations are supplied. All execution worlds use one grid generator. Transfer to unfamiliar symbol inventories, unreliable checks, and cues with spurious features remains open.

Sparse writes still require a global solve and dense storage. A new symbol can invalidate a cached direction. Residuals require extra parameters. Together with the substitution results, these costs make explicit rules and a table a strong alternative in small closed worlds.

\section{Conclusion}
ReflexNN connects a recurrent memory and a learned threshold controller through a register that converts accepted reads into stable addresses. This design allows an edit to be traced from individual weights to the executions that can depend on it. Refining a caller preserves old behavior in the tested curriculum. The sharp decline in feasible protected writes identifies a concrete obstacle to extending the same design to larger memories.

\section*{Impact Statement}
A single erroneous lesson or check can change many downstream decisions. The guarantees here assume registered inputs and a fixed checker. They offer no assurance for safety-critical use.

\clearpage
\section*{AI Disclosure Statement}
OpenAI Codex assisted with source and literature review, drafting and typesetting, mathematical derivations, figure design and rendering, and the design, coding, and execution of the retrospective analyses. Checks included retraining against archived execution digests, comparing restricted solves with the original update implementation, evaluating the private-unit expression by a second counting method, and reconstructing the illustrated states and ranks from checkpoints. These are internal consistency checks.

\bibliography{references}
\bibliographystyle{icml2027}
\clearpage
\onecolumn
\appendix
\captionsetup{hypcap=false}
\section{Implementation and execution}
\label{app:impl}
\paragraph{Parameterization.}
Table~\ref{tab:weights} separates connections from recorded activities and transient state. The controller cannot read the checker's table of true successors.

\begin{center}
\captionof{table}{\textbf{Base network in one world.} Sizes describe mathematical arrays. Signed response matrices are implemented by pairs of nonnegative arrays. The four procedures have separate control networks.}
\label{tab:weights}
\small
\begin{tabular*}{\linewidth}{@{\extracolsep{\fill}}lll@{}}
\toprule
Component & Shape or count & Source and persistence\\
\midrule
Input projection $F$ & $96\times128$ & Fixed, sampled once\\
Cue projection $P$ & $96\times128$ & Hebbian increments\\
Recurrent connections $R$ & $128\times128$ & Symmetric coactivation, zero diagonal\\
Symbol decoder $O$ & $128\times8$ & Supervised identity associations\\
Relation maps $B_0,B_1$ & $2\times128\times128$ & Successor associations and corrections\\
Group matrix $G$ & $8\times128$ & Registered rows, sealed before edge teaching\\
Protected directions & $8\times128$ & Computed from $G$ and cached\\
Comparison gates & 10 across procedures & Selected from the typed predicate pool\\
Conjunction units & 15 across procedures & One unit per induced path\\
Instruction matrices & 15 rows of width 19 in total & Five categorical heads\\
Registers, stack, mask & Task dependent & Reset between executions\\
\bottomrule
\end{tabular*}
\end{center}

\paragraph{Content initialization and numerical conventions.}
For seed $s$, a generator initialized at $s+100000$ samples independent connections with probability 0.08. Nonzero values are uniform on $[0.5,1.5)$. Plastic arrays start at zero. Initial teaching visits identities in ascending order for four passes, followed by two passes in channel and source order over the edges. The second edge presentation invokes protected correction. Selection rounds drives to twelve decimal places and breaks ties stably by index. Dynamics use inverse square roots only for degrees above $10^{-12}$. Swap gains are rounded to twelve decimal places before testing the $10^{-10}$ threshold. Candidate selection takes the largest remaining score above $10^{-12}$, with smallest index winning a tie.

\paragraph{Feasibility and fallback.}
The implementation solves the restricted least-squares problem with relative cutoff $10^{-12}$ and requires maximum absolute residual at most $10^{-10}$. If the direction is infeasible, a unique group with exactly 12 active units can receive a private residual vector for a channel. A conjunction tests that all twelve units are present. Because no registered group contains more than twelve units, this conjunction cannot fire on a different registered group. An ambiguous or shorter group is refused in this fallback. No private residual was needed in the single-edit census. A residual is a separate memory allocation outside the support-restricted matrix premise of Proposition~\ref{prop:cost}.

\paragraph{Control teaching.}
The 17 fields are node kind, child count, cursor, axis, return flag, last operation, register, two current and two target coordinates, selected current and target values, pending identity, target arity, slot, and stack depth. Empty values use $-1$. The 113 candidate predicates include within-type equality, order tests on counts and values, and allowable constants. For each procedure the learner picks the greatest entropy reduction, retaining the earliest candidate on ties within $10^{-12}$. Each induced tree has a depth budget of 12. The initial fit must reproduce every demonstrated instruction. At inference each head must reach 0.5. The five base widths are $(6,5,2,3,3)$, including a null callee and null relation.

\paragraph{Execution limits.}
Each ordinary base or growth run permits up to 512 decisions and stack depth 24. The system rejects repeated workspace states, invalid instructions, unavailable candidates, and attempts beyond the per-read budget. The external evaluator also checks the coordinates of the returned identities against all target leaves. An empty stack alone does not count as success. The starting identity is hidden.

\paragraph{Parameter growth and execution cost.}
Expansion from four procedures to six raises the gate count from 10 to 16 and the conjunction count from 15 to 25. With anchors and labels, control arrays occupy 158,180--179,172 bytes. Including content and logs, the final system takes 1,071,939--1,092,966 bytes in memory.

Mean per-world median execution times were 3.830 ms (learned) and 3.148 ms (fixed) in the base study, and 5.256 and 4.629 ms after growth. These single-machine timings include Python, tracing, and integrity checks in a fixed condition order.

\clearpage
\section{Study design and world-level outcomes}
\label{app:data}
\paragraph{World generation and splits.}
For each symbol, parity selects one of two disjoint 48-feature pools. The first four features of its pool are always active. Eight others are drawn without replacement from the remaining 44. The grid assignment is a random permutation of all eight coordinate pairs, followed by a permutation of the two relation channels. Within each study the control and content ablations share worlds. The base and growth studies use development seeds 230001--230002 and 240001--240002, respectively. Table~\ref{tab:worlds} lists all their held-out worlds. Separate studies share a generator, so they test related task families.

\begin{center}
\captionof{table}{\textbf{World-level counts.} Each base entry is out of 60. The growth columns count old and new tasks separately, each out of 60. One permits one candidate per read. No swaps concerns new growth tasks with recurrence disabled. Aligned rows enumerate separate worlds and do not denote paired samples across studies.}
\label{tab:worlds}
\small
\begin{tabular*}{\linewidth}{@{\extracolsep{\fill}}lrrr@{\qquad\qquad}lrrr@{}}
\toprule
\multicolumn{4}{c}{Base execution} & \multicolumn{4}{c}{Procedure growth}\\
\cmidrule(lr){1-4}\cmidrule(lr){5-8}
Seed & Learned & Untyped & One & Seed & Old & New & No swaps\\
\midrule
230101&60&60&57&240101&60&60&60\\
230102&60&10&60&240102&60&60&47\\
230103&60&10&57&240103&60&60&60\\
230104&60&60&60&240104&60&49&49\\
230105&60&60&60&240105&60&60&60\\
230106&60&30&50&240106&60&60&60\\
230107&60&32&60&240107&60&60&60\\
230108&60&60&60&240108&60&60&60\\
\midrule
Total &480&322&464&Total&480&469&456\\
\bottomrule
\end{tabular*}
\end{center}

\paragraph{Base training and test coverage.}
The 32 demonstrations consist of 20 full goals, eight isolated step calls, and four traversal calls with objects already loaded. The isolated calls vary the selected axis independently of progress on the first coordinate. This constrains a shortcut that would confuse the attribute argument with how much of the object is complete. There are five test categories, each with six starting objects and two cue conditions. They require no movement, a three-step first-axis change, a pair in reversed slot order, a three-object group, or a deeply nested four-object group. Additional slots may wrap around to an earlier identity. The half cue for a symbol is reused across tasks in the same panel.

Of 21,408 decisions, 17,500 occur on raw vectors absent from teaching for that procedure. These vectors include stack depth and identifiers. Their novelty does not entail a previously unseen abstract condition. A successful four-object run visits slots $3,1,0,2$ in the order specified by its tree. Across the base panel the checker rejects 26 candidates in 16 ultimately successful runs. The single-candidate re-execution loses exactly 16 tasks.

\paragraph{Growth training and retention.}
A new 18th state field reports order. The teacher supplies 16 reverse-object demonstrations and eight reverse-group demonstrations. Of the 592 generated decisions, the two new bodies use 144 and 40 records. The two traversal refinements use 48 and 80 records with overlap. The learner need not re-fit every procedure represented on the traces. Three old traversal regions split, adding a test for order zero and three conjunction units. The new callee vocabulary and reverse selectors increase output width to 23. Order is checked by the environment. The 60 new tasks per world include mixed orders, full reversal, and nested calls, balanced between complete and partial cues.

After expansion, old and new full panels are also evaluated at the end of eight alternating fault and correction pairs. Intermediate checks use a smaller 12-task panel per world. A restart after the eighth update preserves the continuation state. All eleven failures after growth share symbol 4 in world 240104, where its half cue ranks fifth with swaps and fourth without. Symbol 7 in world 240102 moves from fourth to third with swaps. Reuse of that one cue accounts for the entire thirteen-task increase.

\paragraph{Re-execution from teaching data.}
We regenerated both curricula from their world seeds and trained the two architectures afresh. In each of the eight base worlds we checked learned, fixed, absent-control, absent-binding, untyped, depth-limited, and recurrence-disabled execution. For growth we checked the initial model, new procedures without revised conditions, whole-region overwrites, the learned model, fixed control, recurrence disabled, and the final revised model. All 112 full-output digests matched the archived values, covering 10,080 task runs. Digest inputs include control decisions, content reads, checks, and final states, with elapsed time excluded. These checks use the original software on the same machine.

\clearpage
\section{Retrospective diagnostics and reproducibility}
\label{app:repro}
\paragraph{Channel exchange.}
We use the initial base checkpoint for each branch, with no fitting on test examples. To revise content, we visit $(r,i)$ in lexicographic order and explicitly teach the old target of $(1-r,i)$. To revise control, we locate the two active \op{RECALL} units using stored teaching states and change just the relation field to its complement. Every swapped branch receives the same swapped checker. In the branch with neither edit, 296 runs exhaust three candidates, 78 lack another supported candidate, and 10 repeat the workspace. With only control revised, 294 exhaust the budget and 88 lack a supported candidate. The two successful movement tasks in that branch are the two cue conditions of a single start and goal in world 230108. We compare success, task category, failure code, final workspace, decision count, and number of checks with the original run. Matching this record does not require matching intermediate neural activity.

\paragraph{Exhaustive single-edge edits.}
For each $r,i,j$ with $j$ different from the original target, we evaluate both writes against the unedited drive. The ordinary delta uses the active group normalized by its squared Euclidean norm. The protected variant invokes the network's correction method on a fresh clone. We decode all eight rows of that relation through the same recurrent dynamics and symbol readout. Other-source first-choice changes under ordinary writes occur in worlds 230105 (four) and 230106 (nine). An alternate edge may be inconsistent with the grid. This diagnostic tests the response matrix directly. The channel exchange separately retains a consistent task environment.

\begin{center}
\captionof{table}{\textbf{Retrieval census.} Hits among 59,136 labeled observations. Top three includes the first choice. The baseline compares each incoming set of features with every taught cue using intersection over union.}
\label{tab:census}
\small
\begin{tabular*}{.9\linewidth}{@{\extracolsep{\fill}}lrrrr@{}}
\toprule
Method & First choice & Rate & Top three & Rate\\
\midrule
No recurrent swaps & 53,323 & 90.17\% & 58,759 & 99.36\%\\
Sparse recurrence & 53,542 & 90.54\% & 58,732 & 99.32\%\\
Jaccard retrieval & 58,854 & 99.52\% & 59,136 & 100.00\%\\
\bottomrule
\end{tabular*}
\end{center}

\paragraph{Why Jaccard reaches the ceiling.}
The census contains 58,574 distinct within-world observations with a single possible identity, 278 with two, and two with three. Each compatible source contributes one labeled example for that observation. A deterministic function of only the world and the observed features can get at most one of these labels right with its first choice. All full cues have equal size, so every compatible source ties for maximum Jaccard similarity. A fixed tie break attains the bound of 58,854. The result depends on uniform enumeration and pure feature deletion. It need not hold for insertions, noisy features, or unequal prior probabilities.

\paragraph{Substitution protocol.}
We retain the examples, state representation, read budget, and termination rules. For logical execution, we evaluate every nonzero literal of a route, require a unique matching route, and take its previously learned instruction. Jaccard reads use only the stored complete cues. The relation table takes the last accepted target for each key in the teaching log. Substitutes have no access to the hidden checker table. The reference model, integrity checks, and instrumentation remain in the runtime. The comparisons exclude latency and memory claims. They do not test a separately trained symbolic learner.

\paragraph{What the trace figures encode.}
The content panels use zero-based indices. In Figure~\ref{fig:net}, the source and recurrent maps display unit $16u+v$ at row $u$ and column $v$. The weight block uses ascending unit indices from the two active sets. Score bars follow identity order, with identity 0 at the top. A darker control edge belongs to the firing route. The rejected-candidate arrow describes a possible retry. This particular read succeeds on its first check and needs no recurrent swaps. Figure~\ref{fig:circuit} shows the canonical group of each accepted identity. Shaded intervals include recall, commitment, and return, while the preceding call belongs to the parent procedure.

\paragraph{Replication materials.}
For internal verification, we used 16 checkpoints, the original modules, numerical inputs to all six figures, and a runner that compares 11 reports with archived values. The checks cover the single-edge census, channel exchange, inference comparisons, and capacity study. The code and checkpoints are separate from this preprint.

\clearpage
\section{Feasibility as the number of symbols grows}
\label{app:capacity}
\paragraph{Design.}
Each seed from 510101 to 510132 defines one projection and 128 cues. We use nested prefixes for all eleven sizes. The two cue families alternate and use the same construction as Appendix~\ref{app:data}. We compute $G$ directly from $F$ and the cues, before plastic changes to the cue projection. All sampled groups have 12 active units and are unique within their world. This diagnostic concerns canonical relation inputs. It requires neither a grid for the larger vocabularies nor a learned controller.

\paragraph{Two feasible sets.}
For source $i$ and its active set $S_i$, we compute the least-squares solution of $G_{:,S_i}v=e_i$. For the unrestricted comparison we solve $GV=I$ and assess the residual of each column separately. Both problems use a relative singular-value cutoff of $10^{-12}$ and require a finite solution with maximum absolute residual at most $10^{-10}$. The norm factor for a feasible source is $\sqrt{|S_i|}\|v\|_2$. Table~\ref{tab:scale} averages it over feasible sources only. We draw 10,000 bootstrap samples of 32 whole worlds, sharing resampling indices across sizes within each design. Intervals use the 2.5th and 97.5th percentiles. A constant sample gives a degenerate interval and does not rule out failures on new draws.

\begin{center}
\captionof{table}{\textbf{Restricted and unrestricted writes.} Each row pools 32 worlds per design. Active and free count feasible sources under restricted and unrestricted writes on the projected groups. The All column counts worlds where every restricted write is feasible. Private gives the number of projected sources with an exclusive active unit. Uniform counts feasible sources in the independent control.}
\label{tab:scale}
\small
\begin{tabular*}{\linewidth}{@{\extracolsep{\fill}}rrrrcrrrr@{}}
\toprule
Symbols & Sources & Active & Free & Active \% [95\% interval] & All & Private & Norm & Uniform\\
\midrule
4   &128 &128&128&100.00 [100.00, 100.00]&32&128&1.33&128\\
8   &256 &256&256&100.00 [100.00, 100.00]&32&255&1.71&256\\
12  &384 &381&384&99.22 [98.44, 100.00]&29&364&2.18&382\\
16  &512 &483&512&94.34 [91.80, 96.48]&15&438&2.61&498\\
20  &640 &528&640&82.50 [79.38, 85.47]&0&493&2.93&572\\
24  &768 &526&768&68.49 [65.23, 71.88]&0&505&2.99&577\\
32  &1,024&524&1,024&51.17 [48.24, 54.10]&0&519&3.12&453\\
48  &1,536&501&1,536&32.62 [30.92, 34.25]&0&499&3.27&175\\
64  &2,048&441&2,048&21.53 [20.17, 22.90]&0&438&3.35&52\\
96  &3,072&367&3,072&11.95 [10.87, 13.02]&0&367&3.40&2\\
128 &4,096&286&331&6.98 [6.20, 7.76]&0&286&3.41&0\\
\bottomrule
\end{tabular*}
\end{center}

\paragraph{Uniform control and an analytic lower bound.}
For each seed from 520101 to 520132 we independently draw rows as uniform $K$-subsets of $U$ units, with $K=12$ and $U=128$. Fix one tagged row. The probability that a second row avoids a specified set of $j$ tagged units is $\binom{U-j}{K}/\binom{U}{K}$. The other $n-1$ rows are independent. Inclusion--exclusion on the $K$ events that a tagged unit goes unused gives
\begin{equation}
\Pr(\text{a private unit})=\sum_{j=1}^K(-1)^{j+1}\binom Kj
   \left[\frac{\binom{U-j}{K}}{\binom UK}\right]^{n-1}
 \ \leq\ \Pr(\text{a feasible restricted write}).
\end{equation}
An independent integer recurrence starts with $K$ untouched units. If $m$ remain, then $\binom mh\binom{U-m}{K-h}$ possible next rows leave $m-h$. Exact rational probabilities from the two methods agree at all sizes. At $n=128$, the analytic lower bound is still positive ($0.00446\%$) even though no uniform source in our sample admits a restricted write.

\paragraph{Implementation checks.}
At 128 symbols the mean rank of $G$ is 113.34. All 3,810 restricted failures at that size meet the eligibility test for an extra residual. Their eligibility does not imply correct retrieval. We compared the generator, groups, feasibility decisions, and directions against the original implementation at nine seed--size combinations. These checks exercised 480 corrections, including 380 residual writes. The largest target error or change to another source was below $1.1\times10^{-14}$.

\end{document}